\documentclass[letterpaper]{article} %
\usepackage{aaai2027}  %
\usepackage[hyphens]{url}  %
\usepackage{graphicx} %
\usepackage{natbib}  %
\usepackage{caption} %
\usepackage{algorithm}
\usepackage{algorithmic}
\usepackage{booktabs}
\usepackage{amsmath,amssymb}

\providecommand{\z}{\boldsymbol{z}}
\providecommand{\q}{\boldsymbol{q}}

\newcommand{\gain}[1]{#1}
\newcommand{\loss}[1]{#1}
\newcommand{\bestcell}[1]{\bfseries\boldmath #1}
\newcommand{\secondcell}[1]{\underline{#1}}

\title{Rethinking Latent Reasoning Methods:\\ Latent Reasoning LLMs Have Not Taken Advantage of Token Continuity}
\author{
    Zhi Zheng,
    Wei Liu,
    Wee Sun Lee
}
\affiliations{
    School of Computing, National University of Singapore\\
    zhi.zheng@u.nus.edu, weiliu87@nus.edu.sg, dcsleews@nus.edu.sg
}

\begin{document}

\maketitle

\begin{abstract}
Latent reasoning methods replace explicit chain-of-thought with continuous hidden states, motivated by the view that continuous latent tokens are a richer medium for reasoning than discrete tokens. We test whether current methods take advantage of this continuity, i.e., whether their accuracy depends on input-dependent variation of the communicated latent states. Using vector quantization (VQ) as an intervention on CODI, Coconut, and their SIM-CoT-supervised variants, we force each latent state through a small position-specific codebook under otherwise matched training. \textbf{Our main finding is that latent reasoning keeps its accuracy even when this interface collapses}: the codebooks rapidly collapse to a single active vector per position, so every input receives the same latent tokens, yet the quantized models retain most of the accuracy of their continuous counterparts (41.56 vs.\ 41.94 average accuracy for CODI on Llama-3.2-1B, and within 0.7 points on three other backbones). Collapse survives standard anti-collapse remedies, and larger codebooks bring no monotonic benefit. Controls indicate that latent rollout matters during training rather than as an input-dependent channel at inference. The finding yields a faster inference method, Q-Latent: for checkpoints with verified collapse, the learned states are injected as a deterministic prefix instead of being rolled out recurrently, reproducing rollout accuracy exactly while reducing end-to-end time to $0.67\times$ on Llama-3.2-1B. Our claims are limited to the tested objectives, six latent slots, and backbones of up to 3B parameters.
\end{abstract}

\begin{links}
    \link{Code}{https://github.com/zz1358m/Q-Latent-Reasoning}
\end{links}

\section{Introduction}

Large language models often improve their ability to solve challenging problems by performing additional computation before producing a final answer. The most common way to externalize this computation is chain-of-thought (CoT) reasoning, in which the model generates intermediate natural-language steps before arriving at an answer \citep{wei2022chain,kojima2022large,zheng2025reasoning}. Subsequent work has extended this paradigm through self-consistency, rationale bootstrapping, search over reasoning trajectories, and process supervision \citep{wang2022self,zelikman2022star,yao2023tree,lightman2023lets}. However, each reasoning step must be generated autoregressively as a text token, increasing decoding latency and KV-cache usage.

\begin{figure}[t]
\centering
\includegraphics[width=\columnwidth]{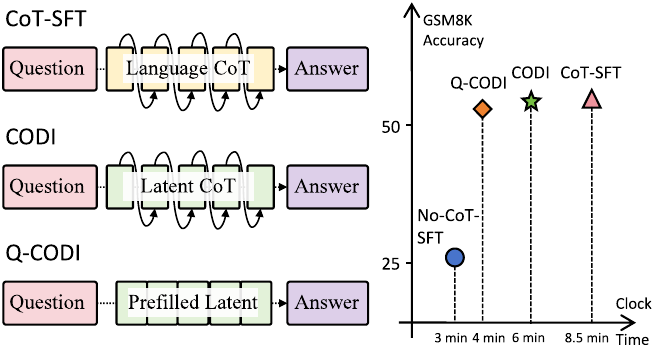}
\caption{Accuracy--clock-time comparison on GSM8K. CODI shortens explicit CoT, while Q-CODI prefill further removes recurrent latent rollout at exactly the accuracy of Q-CODI rollout, improving the measured accuracy--time trade-off under the same evaluation setting.}
\label{fig:main}
\end{figure}

Latent reasoning is a recent attempt to keep the benefit of intermediate computation while avoiding the full cost of explicit text. Instead of generating every reasoning step as natural language, the model performs part of the computation in hidden-state space. We study two representative families: Coconut-style recurrent latent reasoning \citep{hao2024training} and CODI-style self-distillation \citep{shen2025codi}, with SIM-style local supervision as an additional contrast \citep{wei2025sim} (SIM-CoT + Coconut and SIM-CoT + CODI). These methods share an attractive assumption: \textit{continuous latent tokens must be a compact and expressive medium for reasoning, potentially carrying more information per step than discrete language tokens.}

The motivation of this paper is to test the following research question: \textbf{RQ: whether current objectives actually make use of the representational freedom of continuous latent tokens.} We define \emph{taking advantage} of token continuity behaviorally, as an accuracy benefit from input-dependent variation of the communicated latent states. If performance depends on a rich, high-dimensional communication channel, then constraining that channel through a small \textbf{vector-quantized bottleneck} \cite{oord2017neural} should substantially degrade the learned behavior. To test this, we train continuous and quantized variants from the same pretrained initialization under matched data, objectives, latent-token budgets, and optimization settings, with quantization introduced from the beginning of latent-reasoning training.

\textbf{Our main finding is that latent reasoning keeps its accuracy even when the latent interface collapses.} Under quantization, each position-specific codebook converges to a single active vector, so the latent tokens no longer depend on the input, yet accuracy stays close to the continuous model: Q-CODI reaches 41.56 average accuracy versus 41.94 for CODI. Three findings support this. \textbf{Finding~1}: although not universal, rapid single-code collapse recurs across codebook sizes, data formats, backbones, and standard anti-collapse remedies. \textbf{Finding~2}: increasing the number of available codes neither prevents collapse nor monotonically improves accuracy. \textbf{Finding~3}: collapsed bottlenecks retain most of the accuracy across datasets, objectives, base language models, and training protocols. Two controls sharpen the interpretation: the unmodified CODI is co-adapted to its latents, but brief fine-tuning with a collapsed interface restores most of its accuracy, and six learned tokens trained without rollout recover only half of CODI's gain. Rollout therefore matters for training, not as an input-dependent channel at inference.

Building on this observation, we develop \textbf{Q-Latent}, a prefill-based latent-reasoning method that replaces repeated latent-token generation with deterministic hidden-state prefill. In the 1B-LLaMA CODI setting (Figure~\ref{fig:main}), Q-CODI prefill reduces measured end-to-end time to $0.67\times$ (the same ratio holds for Q-Coconut) at exactly the accuracy of Q-CODI rollout, which is 2.51 points below continuous CODI on GSM8K, where time is measured, and 0.38 points below on the three-dataset average. Our contributions are as follows:
\begin{itemize}
    \item \textbf{Collapsed latent tokens retain accuracy.}
    Prior analyses report related symptoms in trained latent-reasoning models by observation \citep{zhang2025latent,cui2026supervision,li2026dynamics}. To our knowledge, we provide the first matched-training intervention that removes within-token continuity and measures its accuracy cost: 0.38 points for CODI and 1.52--2.80 points for step-supervised SIM variants, while Coconut improves. In the collapsed configurations, codebooks become deterministic, larger nominal codebooks provide no monotonic benefit, and accuracy is largely retained.

    \item \textbf{Prefill-based latent reasoning.}
    We leverage verified collapse to develop Q-Latent, which replaces recurrent latent rollout with deterministic hidden-state prefill. Prefill reproduces rollout accuracy exactly on every tested dataset and backbone while reducing measured end-to-end time to $0.67\times$ in the 1B LLaMA setting.
\end{itemize}

\section{Preliminaries}

\subsection{Latent Reasoning as Hidden-State Computation}

Let $\boldsymbol{x}$ be the input question, $\boldsymbol{r}=(r_1,\ldots,r_n)$ an explicit natural-language rationale, and $\boldsymbol{y}=(y_1,\ldots,y_t)$ the final answer. CoT generates $\boldsymbol{r}$ token by token before $\boldsymbol{y}$ \citep{wei2022chain}, so every rationale token adds an autoregressive step and a KV-cache entry.
Latent reasoning compresses some or all rationale tokens with fewer continuous hidden states, following a broader move toward hidden, implicit, or internalized reasoning \citep{hao2024training,geiping2025scaling,zelikman2024quiet,he2026reasoning,wei2025sim,shen2025codi,zheng2026beyond}. Instead of decoding a text rationale $\boldsymbol{r}$, the model constructs a latent trajectory as $\z_{1:T} = (\z_1,\ldots,\z_T), \ \z_\ell \in \mathbb{R}^d$, and predicts the answer from the input and the latent trajectory as follows:
\begin{equation}
  p_\theta(\boldsymbol{y} \mid \boldsymbol{x})
  =
  \prod_{j=1}^{t} p_\theta(y_j \mid \boldsymbol{x},\z_{1:T},\boldsymbol{y}_{<j}).
\end{equation}
The intended advantage is that a small $T$ can replace a much longer textual rationale length $n$. A common motivation is that, because $\z_\ell$ lies in $\mathbb{R}^d$, \textbf{it can carry a higher-bandwidth state than a vocabulary token}. We use \emph{within-token continuity} specifically for input-dependent variation of $\z_\ell$ at a fixed position. This is distinct from discrete selection capacity and from sequence capacity across positions: one deterministic vector per position can still act as a depth marker or learned soft prefix. Our diagnostic asks whether current objectives require the additional content-dependent precision inside each communicated state.

\begin{figure*}[t]
\centering
\begin{tabular}{cc}
\includegraphics[width=0.42\textwidth]{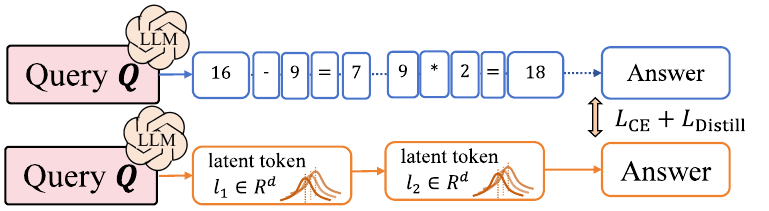} &
\includegraphics[width=0.385\textwidth]{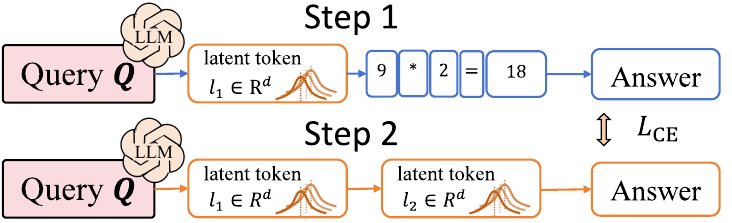} \\
\small (a) CODI & \small (b) Coconut \\[4pt]
\includegraphics[width=0.42\textwidth]{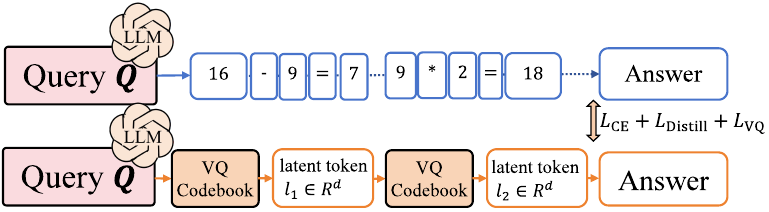} &
\includegraphics[width=0.385\textwidth]{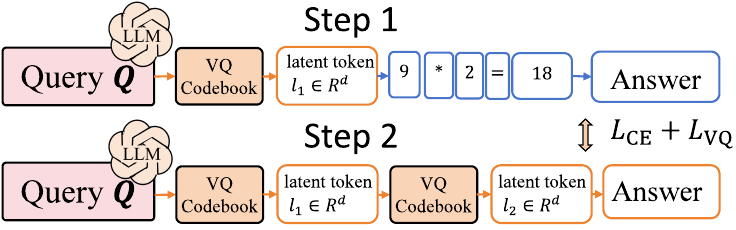} \\
\small (c) Q-CODI (Ours) & \small (d) Q-Coconut (Ours)
\end{tabular}
\caption{Where the intervention occurs. CODI distills a textual rationale into latent tokens, while Coconut recurrently replaces textual steps with hidden states. Q-CODI and Q-Coconut quantize each communicated latent state. The base task objective and surrounding architecture are matched; the intervention changes the communicated representation and introduces the VQ optimization terms.}
\label{fig:method-comparison}
\end{figure*}

\subsection{Existing Latent-Reasoning Methods}

The latent-reasoning methods studied here retain the standard autoregressive cross-entropy (CE) objective. For a target sequence $\boldsymbol{u}$ conditioned on context $c$ and decoder parameters $\psi$,
\begin{equation}
  \begin{aligned}
    \mathcal{L}_{\mathrm{CE}}(\boldsymbol{u}\mid c;\psi)
    &=-\sum_i \log p_\psi(u_i\mid c,\boldsymbol{u}_{<i}),\\
    \mathcal{L}_{\mathrm{ans}}
    &=\mathcal{L}_{\mathrm{CE}}(\boldsymbol{y}^\star\mid \boldsymbol{x},\z_{1:T};\theta).
  \end{aligned}
\end{equation}

\paragraph{Coconut.}
Coconut recurrently feeds the last hidden state back as the next latent input and progressively replaces explicit rationale tokens with these continuous thoughts \citep{hao2024training}. Its latent-stage objective is the final-answer CE, $\mathcal{L}_{\mathrm{Coconut}}=\mathcal{L}_{\mathrm{ans}}$, which supervises the completed rollout more directly than any individual latent state.

\paragraph{CODI.}
CODI uses self-distillation to compress an explicit teacher CoT into a short student latent sequence \citep{shen2025codi}. Its objective combines the student answer CE, teacher rationale/answer CE, and alignment between the teacher and student representations:
\begin{equation}
  \mathcal{L}_{\mathrm{CODI}}
  = \mathcal{L}_{\mathrm{ans}}
  + \lambda \mathcal{L}_{\mathrm{distill}}
  + \gamma \mathcal{L}_{\mathrm{teacher}}.
\end{equation}
This aggregate alignment need not impose a one-to-one correspondence between latent slot $\z_\ell$ and textual rationale segment $\boldsymbol{r}^{(\ell)}$, making CODI a natural test of whether within-token continuity is behaviorally necessary.

\paragraph{SIM-CoT.}
SIM-CoT adds an auxiliary decoder that reconstructs the aligned textual rationale segment from each latent slot \citep{wei2025sim}:
\begin{equation}
  \mathcal{L}_{\mathrm{SIM}}
  =
  \mathcal{L}_{\mathrm{ans}}
  +
  \alpha \sum_{\ell=1}^{T}
  \mathcal{L}_{\mathrm{CE}}(\boldsymbol{r}^{(\ell)\star}\mid \z_\ell;\phi).
\end{equation}
The decoder is removed at inference. This local constraint contrasts with aggregate answer or representation supervision.

\subsection{Related Analyses and Fixed-Token Methods}

\paragraph{Analyses of latent reasoning.}
Recent studies analyze CODI, Coconut, and their supervised variants directly. Probing and patching studies have found alternating storage/computation roles, decodable bridge states, partial rather than complete iterative execution, and exploration or backtracking trajectories \citep{goyal2025scratchpad,liang2026stepwise,cui2026search}. Cross-method studies further report shortcut solutions, implicit pruning, and a supervision-dependent trade-off between faithful intermediate structure and diverse hypotheses \citep{cui2026supervision,dilgren2026interpretable}. Causal and geometric work tests whether individual latent steps or subspaces affect the answer, revealing staged non-local influence and warning that decodability or visually structured trajectories alone do not establish mechanism \citep{zhang2025latent,li2026dynamics,aswal2026observable}. A dynamical-systems view distinguishes attractor-like CODI trajectories from expanding Coconut trajectories \citep{duraipandian2026dynamical}. These works examine trained continuous models, which cannot tell whether the training objective needs continuity. We instead remove continuity during matched training and measure the accuracy cost.

\paragraph{Fixed-token computation.}
Pause tokens append learned, input-independent tokens that give the model extra computation before answering \citep{goyal2024pause}; prefix and prompt tuning learn input-independent continuous vectors \citep{li2021prefix,lester2021power}; and System-1.5 reduces recurrent latent cost with dynamic shortcuts \citep{wang2025system}. We do not design fixed tokens. We show that latent states trained to be continuous and input dependent become fixed under quantization at little accuracy cost, and Q-Latent is a conversion conditioned on that verified collapse. Codebook collapse is itself a known VQ pathology with known remedies \citep{huh2023straightening,zheng2023online,mentzer2024finite}, so we test whether it survives them.

\section{Method}
\label{sec:vq-methodology}
\subsection{VQ as a Continuity Probe}

To evaluate whether current latent-reasoning objectives require within-token continuity, we insert VQ exactly at the interface through which one latent state is communicated to the next step. Every continuous--quantized pair begins from the same pretrained language-model initialization and uses the same data, base objective, latent-token budget, training horizon, curriculum, and optimizer schedule. The quantized model is trained end-to-end with VQ present from the first latent-reasoning update. We additionally evaluate a CODI-initialized fine-tuning path, testing whether the same pattern persists when VQ is introduced after continuous latent training.

Figure~\ref{fig:method-comparison} shows the two insertion points. In Q-CODI, the student branch first produces $\z_\ell$ through the original latent projection; VQ then replaces that vector before it is consumed by the next student step or the answer decoder. The teacher branch and CODI distillation path remain unchanged. In Q-Coconut, VQ acts on the recurrent last hidden state before it is inserted as the next continuous-thought embedding. For Q-SIM-CODI and Q-SIM-CoT, the auxiliary step decoder reads the quantized state rather than the pre-quantized vector.

\paragraph{VQ bottleneck.}

Vector quantization provides a standard way to force continuous representations through a discrete codebook \citep{oord2017neural}. We use a position-specific codebook $E^{(\ell)}\in\mathbb{R}^{K\times d}$ for latent slot $\ell$. Given $\z_\ell\in\mathbb{R}^d$, nearest-neighbor assignment and the straight-through state are
\begin{equation}
  \begin{aligned}
  c_\ell
  &=\arg\min_{k\in\{1,\ldots,K\}}
    \|\z_\ell-E^{(\ell)}_k\|_2^2,\\
  \q_\ell&=E^{(\ell)}_{c_\ell},\qquad
  \q_\ell^{\mathrm{ST}}
  =\z_\ell+\operatorname{sg}(\q_\ell-\z_\ell).
  \end{aligned}
\end{equation}
The forward value of $\q_\ell^{\mathrm{ST}}$ is the selected code $\q_\ell$, while its gradient with respect to $\z_\ell$ is the identity. Each codebook is updated by exponential moving averages of its assigned vectors rather than by gradients.

\paragraph{Warmup objective.}
To avoid an abrupt switch from continuous states to randomly initialized codes, the task loss consumes an interpolated straight-through state during the first $\rho$ fraction of training:
\begin{equation}
\label{eq:vq-warmup}
\begin{aligned}
  \widetilde{\z}_\ell(s)
  &=(1-\alpha_s)\z_\ell+\alpha_s\q_\ell^{\mathrm{ST}},\\
  \alpha_s&=\min\!\left(1,\frac{s}{\rho S}\right),\\
  \mathcal{L}_{\mathrm{warm}}(s)
  &=\mathcal{L}_{\mathrm{base}}\!\left(\widetilde{\z}_{1:T}(s)\right)
  +\eta\mathcal{L}_{\mathrm{VQ}},\\
  \mathcal{L}_{\mathrm{VQ}}
  &=\beta\sum_{\ell=1}^{T}\left\|\z_\ell-\operatorname{sg}(\q_\ell)\right\|_2^2 .
\end{aligned}
\end{equation}
Here $s$ and $S$ denote the current and total training steps, $\operatorname{sg}$ stops gradients, and $\rho=0.05$ in the reported runs.

After $s\geq\rho S$, the task loss receives only quantized states. $\mathcal{L}_{\mathrm{base}}$ is exactly the corresponding Coconut, CODI, or SIM objective; because the codebook uses EMA updates, $\mathcal{L}_{\mathrm{VQ}}$ contains only the commitment term, and no code-prediction target or additional supervision is introduced.

\paragraph{Capacity and observed collapse.}

\begin{figure}[t]
    \centering
    \includegraphics[width=\linewidth]{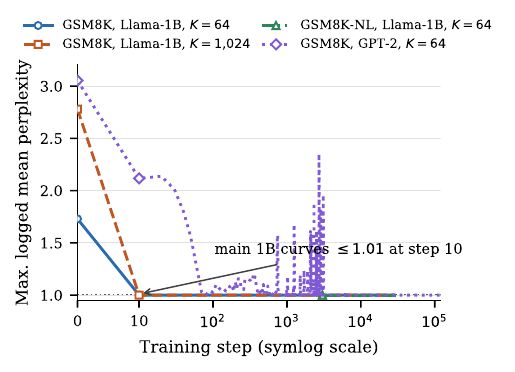}
\caption{Q-CODI collapse across codebook sizes, data formats, and backbones. Mean perplexity over the six position-specific codebooks (maximum repeated record per step, no smoothing). The Llama-1B runs reach 1 by step 10; GPT-2 fluctuates early and stays below 1.01 after step 6,130.}
\label{fig:codebook-collapse}
\end{figure}

The codebook size $K$ controls nominal interface capacity: at each latent position, the model selects one of $K$ learned vectors. Nominal size and realized usage can diverge in VQ models \citep{oord2017neural,takida2022sqvae}. We log codebook perplexity and the active-code fraction throughout training. Across the configurations highlighted in Figure~\ref{fig:codebook-collapse}, the codebooks approach perplexity one and active fraction $1/K$, so code selection becomes effectively input independent at a given position.

\begin{table*}[t]
\centering
\small
\begin{tabular*}{\textwidth}{@{\extracolsep{\fill}}lccccccccc@{}}
\toprule
& \multicolumn{2}{c}{GSM8K} & \multicolumn{2}{c}{GSM-Hard} & \multicolumn{2}{c}{SVAMP} & \multicolumn{2}{c}{Avg.} & \\
Model & Acc. & Tok. & Acc. & Tok. & Acc. & Tok. & Acc. & Tok. & $\Delta$ \\
\midrule
CoT-SFT & 52.31 & 30.6 & \bestcell{12.28} & 35.6 & 58.00 & 16.3 & 40.86 & 27.5 & -- \\
Answer-SFT & 26.38 & 4.2 & 6.37 & 4.8 & 35.33 & 4.1 & 22.70 & 4.4 & -- \\
\midrule
CODI & \secondcell{53.53} & 7.21 & \bestcell{12.28} & 8.22 & 60.00 & 7.11 & \secondcell{41.94} & 7.51 & -- \\
SIM-CODI & \bestcell{54.36} & 7.20 & \secondcell{12.05} & 8.27 & \secondcell{60.33} & 7.10 & \bestcell{42.25} & 7.52 & -- \\
\midrule
Q-CODI, $K=1$ & 48.75 & 7.22 & 11.37 & 8.17 & 56.67 & 7.11 & 38.93 & 7.50 & \loss{$-3.01$} \\
Q-CODI, $K=64$ & 51.02 & 7.23 & 11.98 & 8.31 & \bestcell{61.67} & 7.11 & 41.56 & 7.55 & \bestcell{\loss{$-0.38$}} \\
Q-CODI, $K=1024$ & 49.20 & 7.20 & 11.22 & 8.18 & 54.33 & 7.12 & 38.25 & 7.50 & \loss{$-3.69$} \\
Q-CODI, $K=10240$ & 49.58 & 7.20 & 11.37 & 8.23 & 55.33 & 7.12 & 38.76 & 7.52 & \loss{$-3.18$} \\
\midrule
Q-CODI-FT, $K=1024$ & 50.57 & 7.20 & 11.45 & 8.20 & 57.60 & 7.10 & 39.87 & 7.50 & \secondcell{\loss{$-2.07$}} \\
\midrule
Q-SIM-CODI, $K=64$ & 48.75 & 7.20 & 11.60 & 8.14 & 58.00 & 7.12 & 39.45 & 7.49 & \loss{$-2.80$} \\
Q-SIM-CODI, $K=1024$ & 50.80 & 7.19 & \secondcell{12.05} & 8.22 & 56.33 & 7.10 & 39.73 & 7.50 & \loss{$-2.52$} \\
\midrule
Coconut & 35.63 & 9.23 & 8.19 & 9.78 & 37.00 & 9.11 & 26.94 & 9.37 & -- \\
SIM-CoT & 35.94 & 9.19 & 8.64 & 9.76 & 42.00 & 9.01 & 28.86 & 9.32 & -- \\
Q-Coconut & 41.02 & 9.23 & 8.79 & 9.78 & 45.33 & 9.11 & 31.71 & 9.37 & \gain{$+4.77$} \\
Q-SIM-CoT & 33.97 & 9.19 & 8.34 & 9.76 & 39.70 & 9.01 & 27.34 & 9.32 & \loss{$-1.52$} \\
\bottomrule
\end{tabular*}
\caption{Collapsed bottlenecks retain accuracy on Llama-3.2-1B, and larger codebooks do not monotonically help. Results after GSM8K-Aug training. Q-CODI-FT inserts a 1,024-entry bottleneck into a trained CODI checkpoint and then fine-tunes it. $\Delta$ is the average-accuracy difference from the corresponding continuous baseline (CODI, SIM-CODI, Coconut, or SIM-CoT).}
\label{tab:codi-full}
\end{table*}

\subsection{Q-Latent: Prefill-Based Latent Reasoning}
\label{sec:qlatent}

Q-Latent applies after code-usage analysis confirms that each position-specific codebook selects the same vector for all inputs (Algorithm~\ref{alg:qlatent}). In this regime, recurrent VQ rollout no longer performs content-dependent state selection, so the learned latent sequence can be materialized as a deterministic prefix before answer decoding. We write Q-CODI and Q-Coconut for the VQ-trained checkpoints, and \emph{rollout} and \emph{prefill} for two inference modes of the same checkpoint; Q-Latent is the framework that converts a collapsed interface into prefill.

\begin{algorithm}[t]
\caption{Q-Latent: collapse check and prefill inference}
\label{alg:qlatent}
\textbf{Input}: VQ-trained checkpoint with codebooks $E^{(1:T)}$, calibration set $\mathcal{D}$, question $\boldsymbol{x}$\\
\textbf{Output}: answer $\boldsymbol{y}$
\begin{algorithmic}[1]
\STATE \textit{Offline, once per checkpoint:}
\FOR{$\ell=1$ \TO $T$}
\STATE Run rollout on $\mathcal{D}$ and record the selected codes $c_\ell$.
\IF{$c_\ell$ is not one code $c_\ell^\star$ for all inputs in $\mathcal{D}$}
\STATE \textbf{return} rollout inference (not collapsed).
\ENDIF
\STATE $\boldsymbol{p}_\ell \leftarrow E^{(\ell)}_{c_\ell^\star}$
\ENDFOR
\STATE \textit{Online, per question:}
\STATE Place $\boldsymbol{p}_1,\ldots,\boldsymbol{p}_T$ in the latent positions after $\boldsymbol{x}$ and encode the sequence in one forward pass.
\STATE Decode $\boldsymbol{y}$ autoregressively from the resulting cache.
\end{algorithmic}
\end{algorithm}

Prefill is exact rather than approximate: rollout and prefill feed identical vectors at every latent position, so they produce identical hidden states and answers, while $T$ sequential forward passes become one. Fixed inputs do not mean fixed computation, since each latent position still attends to the question. A checkpoint that retains input-dependent code selection must keep its recurrent rollout. If only some positions collapse, the sequential passes reduce in principle to one plus the number of non-collapsed positions; we evaluate only fully collapsed checkpoints.

\section{Experiments}
\label{sec:experiments}

\paragraph{Datasets.}
Following the common practice in  this field,
we use GSM8K-Aug as the training dataset. The test datasets include \textbf{GSM8K} \citep{cobbe2021training}, \textbf{GSM-Hard} \citep{gao2023pal}, and \textbf{SVAMP} \citep{patel2021nlp}. For harder mathematics, we train Llama-3.2-1B models on MetaMathQA \citep{yu2024metamath} and evaluate on \textbf{MATH-500} \citep{lightman2023lets} and \textbf{AMC23}. We further train and evaluate, each on its own training set, on \textbf{PrOntoQA} \citep{saparov2022language}, \textbf{ProsQA} \citep{hao2024training}, and \textbf{CommonsenseQA} \citep{talmor2019commonsenseqa}. The same three main evaluation sets are also used for the Qwen2.5-0.5B, GPT-2, and Llama-3.2-3B backbone checks.

\paragraph{Evaluated variants.}
\textbf{Q-CODI} applies VQ to the student latent rollout of CODI \citep{shen2025codi}; \textbf{Q-CODI-FT} inserts a 1,024-entry VQ bottleneck into a trained CODI model and then fine-tunes it; \textbf{Q-Coconut} applies VQ to the recurrent latent thoughts of Coconut \citep{hao2024training}; and \textbf{Q-SIM-CODI/Q-SIM-CoT} apply SIM-CoT-style auxiliary supervision \citep{wei2025sim} to the quantized states. All settings use six latent slots.

\paragraph{Evaluation protocol.}
We report exact-match accuracy and mean generated-token count, with unweighted dataset averages. For latent methods, Tok. counts answer tokens and the number of fixed latent slots (6); for CoT-SFT, it includes rationale and answer tokens. In tables, bold and underline denote the best and second-best comparable values. All results are single runs. For the headline comparison we report 95\% bootstrap intervals over test examples, resampling each model independently.

\subsection{Finding 1: Collapse Recurs Across Settings but Is Not Guaranteed}

The Method section introduced codebook perplexity and active-code fraction as realized-capacity diagnostics. Figure~\ref{fig:codebook-collapse} first shows the matched GSM8K/LLaMA-1B comparison: maximum logged mean perplexity falls from 1.73 ($K=64$) and 2.78 ($K=1{,}024$) at step 0 to 1.00 by step 10 and stays there. The GSM8K-NL/LLaMA-1B and GSM8K/GPT-2 curves show that the same endpoint also appears after changing the training format or backbone, although GPT-2 requires a longer transient. Since position-wise perplexity is lower-bounded by one, a six-position mean of one requires all six codebooks to use a single entry.

Collapse recurs under multiple objectives, training protocols, and model families, but it is not guaranteed: code usage must be checked for each checkpoint. Where the lower bound is reached, vectors may still differ across positions, but selection at a fixed position is input independent; only these verified cases motivate deterministic prefill.
\begin{table*}[t]
\centering
\small
\begin{tabular*}{\textwidth}{@{\extracolsep{\fill}}llccccccccc@{}}
\toprule
& & \multicolumn{2}{c}{GSM8K} & \multicolumn{2}{c}{GSM-Hard} & \multicolumn{2}{c}{SVAMP} & \multicolumn{2}{c}{Avg.} & \\
Backbone & Model & Acc. & Tok. & Acc. & Tok. & Acc. & Tok. & Acc. & Tok. & $\Delta$ \\
\midrule
Qwen2.5-0.5B & CoT-SFT & \bestcell{49.96} & 253.16 & \bestcell{19.56} & 303.54 & \bestcell{58.67} & 148.81 & \bestcell{42.73} & 235.17 & -- \\
Qwen2.5-0.5B & Answer-SFT & 4.85 & 7.31 & 2.20 & 8.98 & 2.33 & 6.59 & 3.13 & 7.63 & -- \\
Qwen2.5-0.5B & CODI & \secondcell{26.99} & 8.52 & 5.99 & 11.51 & \secondcell{37.67} & 8.16 & \secondcell{23.55} & 9.40 & -- \\
Qwen2.5-0.5B & Q-CODI, $K=64$ & 26.76 & 8.54 & \secondcell{6.37} & 12.40 & 36.67 & 8.23 & 23.27 & 9.72 & \secondcell{\loss{$-0.28$}} \\
\midrule
GPT-2 & CoT-SFT & \bestcell{40.71} & 27.90 & 8.11 & 38.80 & 32.00 & 15.50 & 26.94 & 27.40 & -- \\
GPT-2 & Answer-SFT & 14.10 & 2.30 & 3.41 & 3.80 & 15.67 & 2.20 & 11.06 & 2.77 & -- \\
GPT-2 & CODI & \secondcell{36.77} & 6.24 & \secondcell{8.19} & 7.55 & \bestcell{37.33} & 6.21 & \bestcell{27.43} & 6.67 & -- \\
GPT-2 & Q-CODI, $K=64$ & 36.69 & 6.25 & \bestcell{8.49} & 7.49 & \secondcell{36.67} & 6.17 & \secondcell{27.28} & 6.64 & \bestcell{\loss{$-0.15$}} \\
\midrule
Llama-3.2-3B & CoT-SFT & \bestcell{71.50} & 27.70 & \bestcell{17.00} & 37.60 & 71.00 & 16.30 & \bestcell{53.17} & 27.20 & -- \\
Llama-3.2-3B & Answer-SFT & 38.30 & 1.20 & 9.50 & 2.60 & 52.90 & 1.20 & 33.57 & 1.67 & -- \\
Llama-3.2-3B & CODI & \secondcell{60.42} & 7.18 & 14.33 & 8.36 & \bestcell{72.67} & 7.11 & \secondcell{49.14} & 7.55 & -- \\
Llama-3.2-3B & Q-CODI, $K=64$ & 58.71 & 7.18 & \secondcell{15.33} & 8.36 & \secondcell{71.33} & 7.11 & 48.46 & 7.55 & \loss{$-0.68$} \\
\bottomrule
\end{tabular*}
\caption{Four training variants across three backbone families. $\Delta$ is the average-accuracy difference from CODI on the same backbone. Accuracy cells are ranked within each backbone, while $\Delta$ is ranked across Q-CODI rows.}
\label{tab:additional-backbone}
\end{table*}

\paragraph{Collapse is not an artifact of one VQ recipe.}
Codebook collapse is a known VQ pathology, so we varied the VQ dynamics. Each position still converged to one code under k-means initialization from continuous CODI latents, dead-code recycling, usage/diversity regularization, and shared or residual codebooks. Collapse also persists when the VQ warmup $\rho$ is 5\%, 10\%, or 20\% on GPT-2 ($K=64$), and with 10\% warmup on Llama-3.2-3B, where logged perplexity falls from 2.17 to 1.00. Finally, $K=1$ has no assignment dynamics at all, yet reaches 38.93 average accuracy versus 41.94 for CODI (Table~\ref{tab:codi-full}). The retained accuracy therefore does not depend on how collapse arises.

\subsection{Finding 2: Codebook Size Has No Monotonic Benefit}

The effect of $K$ is non-monotonic. Q-CODI peaks at 41.56 average accuracy for $K=64$, above $K=1$ (38.93), but increasing $K$ to 1,024 and 10,240 reduces the average to 38.25 and 38.76. Additional nominal entries beyond 64 therefore do not improve accuracy in this sweep. One-code capacity at convergence does not imply equal optimization paths, so a larger codebook can help the model reach a better surviving vector without sustaining greater realized capacity.

\subsection{Finding 3: Collapsed Bottlenecks Retain Accuracy Across Settings}

\paragraph{Across base latent-reasoning methods.}
Table~\ref{tab:codi-full} covers CODI-style distillation, Coconut-style recurrent latent reasoning, and their SIM-supervised variants. Q-CODI with $K=64$ retains 41.56 average accuracy versus 41.94 for CODI ($-0.38$; 95\% bootstrap interval $[-3.4,+2.6]$) at essentially unchanged output length. Q-Coconut rises from 26.94 to 31.71 ($+4.77$), although this may reflect adaptation or regularization rather than mechanistic equivalence. Stronger local supervision raises the cost: Q-SIM-CODI is 2.52--2.80 points below SIM-CODI, and Q-SIM-CoT is 1.52 points below SIM-CoT. SIM trains each latent to decode its own rationale step, and a collapsed code cannot match instance-specific steps, so this auxiliary loss stays high and perturbs training. The larger cost is thus consistent with the decoding loss itself rather than with exploited continuity, although we do not isolate the two. Quantization preserves most of the accuracy across distinct objectives, with a cost that depends on how directly intermediate latent content is supervised.

\paragraph{Across training protocols.}
Q-CODI-FT covers the complementary protocol in which a $K=1024$ bottleneck is inserted into an already trained CODI checkpoint and the model is then fine-tuned. It retains 39.87 average accuracy versus 41.94 for CODI ($-2.07$), so limited degradation appears both when the restricted interface shapes learning from the outset and when it is introduced after continuous latent training.

\paragraph{Across base language models.}
Table~\ref{tab:additional-backbone} compares all four training variants on Qwen2.5-0.5B, GPT-2, and Llama-3.2-3B. Relative to CODI, Q-CODI changes average accuracy by only $-0.28$, $-0.15$, and $-0.68$, respectively.

\begin{table}[t]
\centering
\small
\begin{tabular*}{\columnwidth}{@{\extracolsep{\fill}}lcccc@{}}
\toprule
& \multicolumn{2}{c}{MATH-500} & \multicolumn{2}{c}{AMC23} \\
Model & Acc. & Tok. & Acc. & Tok. \\
\midrule
CoT-SFT & \bestcell{19.40} & 866.30 & \secondcell{5.00} & 870.20 \\
Answer-SFT & 2.40 & 6.00 & 2.50 & 6.00 \\
CODI & 6.00 & 9.16 & \bestcell{10.00} & 7.53 \\
Q-CODI, $K=64$ & \secondcell{6.60} & 10.67 & \bestcell{10.00} & 7.18 \\
\bottomrule
\end{tabular*}
\caption{No degradation on harder mathematical benchmarks. Llama-3.2-1B trained on MetaMathQA. Both latent models are weak in absolute terms (33 vs.\ 30 correct of 500 on MATH-500).}
\label{tab:math-expansion}
\end{table}

\paragraph{Across datasets.}
The main evaluation already spans GSM8K, GSM-Hard, and SVAMP, where the effect is not uniform: Q-CODI changes accuracy by $-2.51$, $-0.30$, and $+1.67$ points, respectively. Tables~\ref{tab:math-expansion} and~\ref{tab:qa-expansion} broaden the comparison to harder mathematical, symbolic, knowledge, and commonsense benchmarks. Q-CODI shows no degradation on MATH-500 and AMC23, where both models are weak in absolute terms, and matches or improves CODI on PrOntoQA, ProsQA, and CommonsenseQA. Table~\ref{tab:nl-training} provides an important boundary under natural-language training, where quantization costs 5.40 points on GSM8K, 0.45 on GSM-Hard, and 1.66 on SVAMP. Even there, Q-CODI keeps 85\% of CODI's average gain over Answer-SFT (36.37 vs.\ 38.87 vs.\ 22.70). The collapsed solution is therefore broadly recoverable but not universally cost-free; why natural-language rationales cost more is left to future work.

\paragraph{Controls: does the continuous model need continuity?}
The comparisons above retrain the model with VQ, so they do not show what an unmodified continuous model uses. Table~\ref{tab:controls} adds two controls. First, we take the unmodified CODI checkpoint and replace each latent with its mean over 1,000 GSM8K-Aug training questions. Average accuracy drops from 41.94 to 26.51, close to Answer-SFT (22.70): the continuous model is co-adapted to its input-dependent latents. This dependence is shallow, however. Fine-tuning the same checkpoint with a collapsed VQ interface, which also carries no instance-specific content, restores 39.87 (Q-CODI-FT). Second, we train six new tokens with learnable embeddings by answer supervision alone, without latent rollout, as in pause tokens and prompt tuning. This reaches 32.31, half of CODI's gain over Answer-SFT, whereas Q-CODI with $K=1$, which also feeds six fixed vectors but is trained with rollout and distillation, recovers 84\%. The value of rollout therefore lies in training rather than in inference-time continuity.

\begin{table}[t]
\centering
\small
\setlength{\tabcolsep}{2pt}
\begin{tabular*}{\columnwidth}{@{\extracolsep{\fill}}lcccc@{}}
\toprule
Model & GSM8K & GSM-Hard & SVAMP & Avg. \\
\midrule
Answer-SFT & 26.38 & 6.37 & 35.33 & 22.70 \\
CODI & \bestcell{53.53} & \bestcell{12.28} & \bestcell{60.00} & \bestcell{41.94} \\
\midrule
CODI, mean latents & 29.34 & 6.52 & 43.67 & 26.51 \\
Q-CODI-FT, $K=1024$ & \secondcell{50.57} & \secondcell{11.45} & \secondcell{57.60} & \secondcell{39.87} \\
\midrule
6-token SFT, no rollout & 38.60 & 9.67 & 48.67 & 32.31 \\
Q-CODI, $K=1$ & 48.75 & 11.37 & 56.67 & 38.93 \\
\bottomrule
\end{tabular*}
\caption{Controls on Llama-3.2-1B. Fixed latents fail without adaptation and recover with it; fixed tokens trained without rollout recover half of CODI's gain.}
\label{tab:controls}
\end{table}

\paragraph{Implication: a compact-conditioning hypothesis.}
The close $K=64$ result, the controls, and the absence of gains from larger codebooks motivate a compact-conditioning hypothesis: under the tested objectives, latent rollout primarily establishes an answer-relevant hidden-state condition rather than communicating input-dependent latent thoughts. We treat this as a hypothesis, not a mechanistic claim. It predicts that injecting the learned states directly should preserve the quantized model's answers, which we test next.

\begin{table}[t]
\centering
\small
\setlength{\tabcolsep}{1pt}
\begin{tabular*}{\columnwidth}{@{\extracolsep{\fill}}lcccccc@{}}
\toprule
& \multicolumn{2}{c}{PrOntoQA} & \multicolumn{2}{c}{ProsQA} & \multicolumn{2}{c}{CommonsenseQA} \\
Model & Acc. & Tok. & Acc. & Tok. & Acc. & Tok. \\
\midrule
CODI & \secondcell{86.20} & 11.67 & \secondcell{51.88} & 6.00 & \secondcell{66.00} & 6.00 \\
Q-CODI, $K=64$ & \bestcell{87.60} & 11.65 & \bestcell{53.12} & 6.00 & \bestcell{67.98} & 6.00 \\
\bottomrule
\end{tabular*}
\caption{Q-CODI on knowledge and commonsense benchmarks, each trained on its own training set.}
\label{tab:qa-expansion}
\end{table}

\begin{table}[t]
\centering
\small
\setlength{\tabcolsep}{1pt}
\begin{tabular*}{\columnwidth}{@{\extracolsep{\fill}}lcccccc@{}}
\toprule
& \multicolumn{2}{c}{GSM8K} & \multicolumn{2}{c}{GSM-Hard} & \multicolumn{2}{c}{SVAMP} \\
Model & Acc. & Tok. & Acc. & Tok. & Acc. & Tok. \\
\midrule
Answer-SFT & 26.38 & 4.20 & 6.37 & 4.80 & 35.33 & 4.10 \\
CODI & \bestcell{48.60} & 7.20 & \bestcell{10.69} & 8.36 & \bestcell{57.33} & 7.10 \\
Q-CODI, $K=64$ & \secondcell{43.20} & 7.22 & \secondcell{10.24} & 8.30 & \secondcell{55.67} & 7.11 \\
\bottomrule
\end{tabular*}
\caption{Natural-language training produces a larger quantization cost.}
\label{tab:nl-training}
\end{table}

\subsection{Q-Latent: Prefill Matches Rollout at Lower Cost}

We convert the collapsed Q-Coconut and Q-CODI checkpoints with Algorithm~\ref{alg:qlatent} and compare rollout and prefill inference of the same checkpoint. Table~\ref{tab:prefill} reports GSM8K, where time is measured.

\begin{table}[!tb]
\centering
\small
\begin{tabular*}{\columnwidth}{@{\extracolsep{\fill}}lccc@{}}
\toprule
Mode & GSM8K Acc. & $\Delta$ & Rel. Time \\
\midrule
Coconut rollout & 35.63 & -- & $1.00\times$ \\
Q-Coconut rollout & \bestcell{41.02} & $+5.39$ & $1.00\times$ \\
Q-Coconut prefill & \bestcell{41.02} & $+5.39$ & \bestcell{$0.67\times$} \\
\midrule
CODI rollout & \bestcell{53.53} & -- & $1.00\times$ \\
Q-CODI rollout & 51.02 & $-2.51$ & $1.00\times$ \\
Q-CODI prefill & 51.02 & $-2.51$ & \bestcell{$0.67\times$} \\
\bottomrule
\end{tabular*}
\caption{Deterministic prefill removes the recurrent cost of Q-Coconut and Q-CODI on GSM8K. Rollout and prefill use the same VQ-trained checkpoint. $\Delta$ is measured from the continuous baseline; relative time is end-to-end wall-clock time over that of the baseline.}
\label{tab:prefill}
\end{table}

For Q-Coconut, rollout reaches 41.02, 5.39 points above Coconut, at the same $1.00\times$ time; prefill preserves 41.02 while reducing measured time to $0.67\times$. For Q-CODI, rollout reaches 51.02 at $1.00\times$, and prefill leaves accuracy unchanged at $0.67\times$. In both families, the accuracy difference from the continuous baseline comes from VQ training, whereas the 33\% reduction in time comes from skipping six recurrent latent steps. Rollout uses a fixed budget of six latent steps in all cases; no dynamic latent length is involved.

The same holds on other datasets and on Llama-3.2-3B, where prefill reproduces Q-CODI rollout accuracy exactly. On Llama-3.2-1B, total evaluation time falls from 8.4 to 6.3 minutes on GSM-Hard (11.98 accuracy in both modes) and from 2.6 to 2.0 minutes on SVAMP (61.67). On Llama-3.2-3B, it falls from 11.6 to 8.1 minutes on GSM-Hard (15.33) and from 4.2 to 2.8 minutes on SVAMP (71.33), i.e., $0.67$--$0.77\times$ overall. Q-Latent targets the latency of latent methods, not their accuracy gap to CoT-SFT.

\section{Conclusion}

Our main finding is that latent reasoning keeps its accuracy even when its latent interface collapses. Under a matched VQ intervention, each latent position converges to one fixed vector, and CODI, Coconut, and their SIM-supervised variants still retain most or all of their accuracy. Current objectives therefore do not take advantage of token continuity in the behavioral sense we define. This does not imply that collapse is universal, that latent tokens are non-causal, or that continuous states are intrinsically unhelpful. For collapsed checkpoints, Q-Latent prefills the six learned states, reproduces rollout accuracy exactly, and reduces measured end-to-end time to $0.67\times$.

\textbf{Limitations.}
All experiments use six latent slots, where CODI and Coconut report their best accuracy \citep{shen2025codi}; we have not tested longer latent budgets, where the relative saving of prefill should grow but collapse is unverified. Backbones are limited to 3B parameters; larger or RL-trained latent-reasoning models are untested. Results are single runs, and natural-language rationales raise the quantization cost.

\textbf{Future work.}
The next step is to design latent reasoning methods that actually use the latent tokens, so that each one carries input-dependent content and compresses more reasoning per step, with the goal of higher accuracy than current methods at the same latent budget. Possible directions include, but are not limited to, vocabulary-space soft labels \citep{deng2025latent}, compressed token-embedding targets \citep{tan2026think}, and multi-token prediction \citep{tan2026pair}.

\section*{Acknowledgments}
This research is supported by the Ministry of Education, Singapore, under its Academic Research Fund Tier 1 (A-8001814-00-00).

\bibliography{paper_references}

\appendix

\clearpage
\section{A. Experimental Settings}
\label{app:settings}

\paragraph{Matched from-the-start protocol.}
In the main continuous--quantized comparisons, both models are trained independently from the same pretrained language-model initialization, and the bottleneck is active from the first latent-reasoning update. Within each pair we match the training data, task and distillation objectives, latent-token budget, effective batch size, optimization steps, learning-rate schedule, and answer decoder. The quantized run adds only the VQ module, its commitment/update terms, and code-usage diagnostics. This gives both interfaces matched training opportunity while testing whether the objective can learn through the restricted channel.

\paragraph{CODI-initialized fine-tuning protocol.}
Q-CODI-FT is reported separately from the main matched comparison. It begins from an already trained CODI checkpoint, inserts the same EMA VQ interface with $K=1024$, and then fine-tunes under the CODI objective, providing a CODI-initialized path alongside from-the-start VQ training.

\paragraph{CODI-family configuration.}
The main CODI-family runs initialize from Llama-3.2-1B-Instruct, use six latent slots, a 2,048-dimensional latent projection, LoRA rank 128, ten epochs, an effective batch size of 128, and a cosine learning-rate schedule with peak learning rate $8\times10^{-4}$. Q-CODI uses position-specific EMA vector quantization with a straight-through estimator. The from-the-start sweep evaluates $K\in\{1,64,1024,10240\}$, and Q-CODI-FT uses $K=1024$. The supervised Q-SIM-CODI variants retain the same auxiliary step-level objective as SIM-CODI.

\paragraph{Coconut-family configuration.}
Coconut and Q-Coconut follow the same progressive latent-stage curriculum and share the same initialization, data order, latent schedule, answer decoder, and optimization budget within each pair. Q-Coconut inserts the same EMA quantizer at every communicated recurrent latent state. Q-SIM-CoT applies its auxiliary supervision to the quantized states without otherwise changing the inference path.

\paragraph{Collapse measurement.}
Training logs record mean VQ perplexity and mean active-code fraction over the six position-specific codebooks. Perplexity is lower-bounded by one at every position, while active-code fraction is lower-bounded by $1/K$. When both logged means reach these bounds, every position must use exactly one entry. We use this criterion to identify collapsed checkpoints rather than assuming that all VQ configurations reach this regime.

\paragraph{Evaluation.}
We use exact-match answer accuracy and mean generated-token count. The main evaluation covers GSM8K, GSM-Hard, and SVAMP. Further evaluations cover MATH-500 and AMC23 (models trained on MetaMathQA), PrOntoQA, ProsQA, and CommonsenseQA (each trained on its own training set), together with Qwen2.5-0.5B, GPT-2, and Llama-3.2-3B backbone checks. The prefill experiment measures end-to-end wall-clock evaluation time under the same evaluation procedure for the continuous baseline, quantized rollout, and quantized prefill of the same checkpoint.

\paragraph{Bootstrap intervals.}
The interval in the main text resamples test examples independently for each model (unpaired, 100,000 resamples) from the reported per-dataset accuracies and test-set sizes (1,319 for GSM8K and GSM-Hard, 300 for SVAMP), and takes the 2.5th and 97.5th percentiles of the difference in the three-dataset average. Relative to CODI on Llama-3.2-1B, the same procedure gives $[-3.4,+2.6]$ for Q-CODI with $K=64$, $[-6.1,+0.0]$ for $K=1$, $[-5.1,+1.0]$ for Q-CODI-FT, $[-12.6,-6.6]$ for six learned tokens trained without rollout, and $[-18.4,-12.4]$ for CODI with mean latents. Because the resampling is unpaired, these intervals are conservative.

\section{B. VQ Integration and Stabilization Attempts}
\label{app:vq-integration}

\paragraph{Common interface.}
For every quantized method, we apply nearest-neighbor VQ after the method has produced its latent vector and before that vector is communicated to the next latent step or the answer decoder. The forward pass therefore uses the selected codebook vector, while a straight-through estimator passes gradients to the latent-producing network. Codebooks are updated by exponential moving averages, and the VQ commitment term is added to the original method objective. The task loss, latent budget, curriculum, and answer-decoding path otherwise remain unchanged.

\paragraph{Method-specific insertion.}
In Q-CODI, the student projection first produces $\z_\ell$; a position-specific quantizer converts it to $\q_\ell$, which replaces $\z_\ell$ in the next student step. Q-SIM-CODI applies its auxiliary step decoder to the quantized state. In Q-Coconut, the recurrent last hidden state is quantized before it is inserted as the next continuous-thought embedding. Q-SIM-CoT uses the same recurrent insertion point and applies its auxiliary supervision to those quantized states. Thus, each continuous--quantized pair differs at the communicated latent interface rather than in the surrounding baseline pipeline.

\paragraph{Quantization warmup.}
Optimization follows the interpolation and commitment objective in Equation~\ref{eq:vq-warmup}. This VQ warmup occupies the first $5\%$ of training and is separate from the optimizer learning-rate warmup, which occupies the first $3\%$ in the CODI-family runs. For progressive Coconut training, interpolation progress is tracked relative to when each latent position is introduced, preventing later positions from entering fully quantized on their first update.

\paragraph{Initialization and clustering.}
The reported tables use the same random codebook initialization and end-to-end EMA updates for all $K$. We additionally explored a clustering-based initialization to rule out the simplest poor-initialization explanation: continuous latent states were collected from the corresponding baseline, separated by latent position, and their cluster centroids were used to initialize the position-specific codebooks. These exploratory runs were not used to select the reported checkpoints and did not produce a qualitatively different stable code-usage regime; we therefore keep them outside the main accuracy tables.

\paragraph{Additional stabilization checks.}
We also tested EMA codebook updates, periodic dead-code recycling from current-batch latent vectors, explicit usage/diversity regularization, shared versus position-specific codebooks, and residual codebooks. These mechanisms address codebook optimization and nominal capacity from different directions. None changed the central empirical pattern: in the reported families, each latent position rapidly converged to one active vector. We consequently report the simplest matched position-specific EMA setting in the main tables and expose per-position perplexity, active-code fraction, and quantization error as diagnostics.

\section{C. Model and Dataset Licenses}
\label{app:licenses}

This section records the upstream terms attached to the artifacts used in the experiments. It is a provenance summary rather than legal advice; users should verify the current upstream terms before redistribution.

\paragraph{Models.}
\begin{itemize}
    \item \textbf{Llama-3.2-1B-Instruct}: Llama 3.2 Community License, \url{https://huggingface.co/meta-llama/Llama-3.2-1B-Instruct}.
    \item \textbf{Llama-3.2-3B-Instruct}: Llama 3.2 Community License, \url{https://huggingface.co/meta-llama/Llama-3.2-3B-Instruct}.
    \item \textbf{GPT-2}: MIT License, \url{https://huggingface.co/openai-community/gpt2}.
    \item \textbf{Qwen2.5-0.5B-Instruct}: Apache License 2.0, \url{https://huggingface.co/Qwen/Qwen2.5-0.5B-Instruct}.
\end{itemize}

\paragraph{Datasets.}
\begin{itemize}
    \item \textbf{GSM8K}: MIT License in the official release, \url{https://github.com/openai/grade-school-math}. GSM8K-Aug is a derived training resource; its original questions inherit GSM8K provenance, while generated rationales remain subject to the terms of the release that produced them.
    \item \textbf{GSM-Hard}: MIT License on the official Hugging Face release, \url{https://huggingface.co/datasets/reasoning-machines/gsm-hard}.
    \item \textbf{SVAMP}: MIT License, \url{https://github.com/arkilpatel/SVAMP}.
    \item \textbf{MATH-500}: the subset is sourced from OpenAI's MIT-licensed PRM800K repository, \url{https://github.com/openai/prm800k}; the Hugging Face mirror at \url{https://huggingface.co/datasets/HuggingFaceH4/MATH-500} does not state a separate dataset license.
    \item \textbf{AMC23}: the current benchmark files do not include a standalone open-data license. AMC problems are credited to the Mathematical Association of America and remain subject to MAA reuse and permission terms.
    \item \textbf{PrOntoQA}: Apache License 2.0 in the original repository, \url{https://github.com/asaparov/prontoqa}.
    \item \textbf{ProsQA}: the files are distributed with the MIT-licensed Coconut research release, \url{https://github.com/facebookresearch/coconut}; the standalone mirror used for preprocessing does not declare a separate dataset license.
    \item \textbf{CommonsenseQA}: MIT License, \url{https://huggingface.co/datasets/tau/commonsense_qa}.
\end{itemize}

\section{D. Scope and Limitations}
\label{app:scope}

\paragraph{What collapses.}
Several VQ systems reported here collapse to one active code at each of six latent positions. For those checkpoints, each position uses a deterministic vector, while different positions may still use different vectors. The result concerns content-dependent within-position variation, not latent sequence length or position-specific conditioning. It neither guarantees collapse in other configurations nor implies that continuous latent states are intrinsically unhelpful.

\paragraph{System scope.}
The latency result compares rollout and prefill inference of the same collapsed checkpoint. It is demonstrated for Q-CODI and Q-Coconut with six latent slots on Llama-3.2-1B and for Q-CODI on Llama-3.2-3B; broader model, sequence-length, and hardware profiles remain future work.

\paragraph{Shortcut mechanisms.}
Final-answer supervision does not guarantee that the intended intermediate process is used \citep{lanham2023measuring,lightman2023lets}. A model may learn $\boldsymbol{x}\rightarrow s(\boldsymbol{x})\rightarrow\boldsymbol{y}$ instead of a structured trajectory $\boldsymbol{x}\rightarrow\z_1\rightarrow\cdots\rightarrow\z_T\rightarrow\boldsymbol{y}$. Controlled masking, state replacement, and stage-wise necessity tests are needed to distinguish these possibilities.

\section{E. Broader Reasoning Context}
\label{app:context}

Chain-of-thought prompting, self-consistency, STaR, Tree-of-Thoughts, and process supervision improve reasoning by spending additional computation in explicit text space \citep{wei2022chain,kojima2022large,wang2022self,zelikman2022star,yao2023tree,lightman2023lets}. Latent approaches instead compress, internalize, or recurrently extend this computation \citep{hao2024training,shen2025codi,wei2025sim,geiping2025scaling,zou2026latent,zelikman2024quiet}. The main text asks whether these methods use the continuity of their latent tokens; this broader context explains why a capacity intervention is useful for separating the existence of extra hidden computation from the precision of the channel that carries it.

\section{F. Future Directions}
\label{app:future}

\paragraph{Token-constrained latent reasoning.}
A direct way to increase realized latent capacity is to make each state predict something verifiable in token space. Candidate objectives include decoding the next explicit reasoning step, reconstructing its token embeddings, matching a distribution under the frozen language-model head, or predicting which tokens are causally needed by the subsequent answer. These constraints need not force latent reasoning to reproduce a single textual chain verbatim. They can instead serve as training-time anchors that make content-dependent intermediate computation necessary. Useful ablations should vary constraint granularity and weight, then measure whether accuracy, latent-slot differentiation, code usage, and intervention sensitivity improve together.

\paragraph{Extending Q-Latent for system acceleration.}
The system-side follow-up of this paper is to further develop Q-Latent. Rather than always executing a full recurrent trajectory, future Q-Latent variants could learn a deterministic code or state selector, compress several latent transitions into one prefill state, or halt recurrence once the answer-relevant condition has formed. This would turn the present capacity intervention into a family of state-level reasoning systems that explicitly trade rollout depth for speed. Evaluation should extend the present controlled rollout--prefill comparison to compressed transitions, broader hardware, and longer latent trajectories, reporting prefill, latent-compute, decode, and KV-cache costs separately. The target is not merely fewer generated tokens, but a reproducible reduction in end-to-end reasoning latency at a controlled accuracy difference.

\end{document}